\documentclass[preprint,11pt]{elsarticle}
\usepackage[margin=1in]{geometry}
\usepackage{amsmath,amssymb,amsthm,mathtools}
\usepackage{graphicx}
\usepackage{booktabs}
\usepackage{float}
\usepackage[hidelinks]{hyperref}
\usepackage{microtype}

\newtheorem{proposition}{Proposition}

\newcommand{\R}{\mathbb{R}}
\newcommand{\T}{\mathbb{T}}
\newcommand{\bx}{\mathbf{x}}
\newcommand{\bk}{\mathbf{k}}

\newcommand{\bm}{\mathbf{m}}
\newcommand{\dd}{\mathrm{d}}
\newcommand{\Rey}{\mathrm{Re}}
\newcommand{\Ra}{\mathrm{Ra}}
\newcommand{\Pran}{\mathrm{Pr}}
\newcommand{\Nu}{\mathrm{Nu}}

\journal{Journal of Computational Physics}

\begin{document}

\begin{frontmatter}

\title{Ultra-weak separable physics-informed neural networks}

\author[aff1]{Bruno Jacob\fnref{eq}}
\author[aff2]{Carlos Antonio Ribeiro Duarte\fnref{eq}}

\fntext[eq]{These authors contributed equally to this work.}

\address[aff1]{Ivo AI, San Francisco, CA, USA}
\address[aff2]{Laboratory for Intelligent Computational Simulations, Federal University of Catal\~ao, Catal\~{a}o, GO, Brazil}

\begin{abstract}
Separable physics-informed neural networks (SPINNs) represent a PDE solution as a low-rank sum of products of one-dimensional networks. Standard SPINNs minimize pointwise residuals, differentiating each network to the full order of the equation. Here we introduce an ultra-weak formulation for $d$-dimensional SPINNs. We test the equation against tensor products of fixed one-dimensional Fourier, sine, and Legendre--Galerkin functions matched to the boundary conditions. Integration by parts moves every spatial derivative of order two or higher onto the test functions, and each modal residual is weighted to approximate a dual norm. At most first-order spatial derivatives of the network are needed, and linear terms reduce to one-dimensional quadratures without forming $N^d$ grids in memory. We compare the ultra-weak and strong formulations on eight problems with matched networks, parameter counts, optimizers, schedules, and iterations. On 3D+1 Cahn--Hilliard, 2D lid-driven cavity flow ($\mathrm{Re} = 1000$), forced Kolmogorov flow ($\mathrm{Re} = 10^4$), and viscous Burgers, the ultra-weak formulation lowers relative $L^2$ error by factors of $3.4$ to $35.4$. On Rayleigh--B\'enard convection at $\mathrm{Ra} = 10^4$ and $10^5$, it reaches velocity errors below $0.4\%$, whereas balanced strong baselines collapse to a near-conducting state. On Kuramoto--Sivashinsky, advection--diffusion, and Korteweg--de Vries, both formulations yield comparable errors under SOAP, while the ultra-weak formulation lowers error by factors of $4.0$ on Kuramoto--Sivashinsky and $4.8$ on Korteweg--de Vries under Adam. Comparisons with dense Fourier-feature PirateNets confirm that the ultra-weak loss drives the main accuracy gain while separable networks reach lower error without dense $N^d$ evaluations in three dimensions.
\end{abstract}


\end{frontmatter}

\section{Introduction}
\label{sec:intro}

Physics-informed neural networks (PINNs)~\cite{raissi2019physics} train continuous neural fields to minimize partial differential equation (PDE) residuals on collocation points. Dense networks such as Fourier-feature PirateNets~\cite{wang2024piratenets} evaluate and differentiate the network at all $N^d$ points of a $d$-dimensional grid. This cost grows rapidly with resolution and spatial dimension. Separable architectures avoid dense point evaluations. Tensor neural networks~\cite{wang2022tnn,wang2024tnn} and separable PINNs (SPINNs)~\cite{cho2023separable} write the solution as a sum of $R$ products of one-dimensional networks, evaluate each branch on $N$ points, and assemble the field by outer products. Recent extensions replace the one-dimensional networks with Kolmogorov--Arnold networks~\cite{jacob2024spikans,heravifard2026cspikan} or add polynomial chaos expansions for stochastic variables~\cite{li2026s2pinn}.

Standard SPINNs train on the strong formulation of the PDE. For an equation of order $p$, forward-mode automatic differentiation differentiates each one-dimensional network $p$ times, and training minimizes the squared residual on the grid. On fourth-order boundary-value problems, buoyancy-driven convection, high-Reynolds flows, and fourth-order phase separation, strong collocation losses suffer from severe ill-conditioning and spectral bias~\cite{krishnapriyan2021characterizing,wang2022when,rathore2024challenges}. They often fail to reach the physical solution even with the SOAP (Shampoo with Adam in the preconditioner eigenbasis) optimizer~\cite{vyas2024soap,wang2025gradient} or rescaled residual weights. Two elementary properties explain this difficulty. First, differentiating a $\tanh$ network $p$ times multiplies its Fourier amplitudes by $(ik)^p$, amplifying high-frequency components and pushing derivative energy past the Nyquist limit of a grid that resolves the solution itself. Second, the $L^2$ norm of a $p$-th order residual weights modal errors by $|\lambda(\bk)|^2 = O(k_{\max}^{2p})$, so high wavenumbers dominate the gradient while low wavenumbers carry most of the solution. Section~\ref{sec:analysis} states both properties precisely.

Weak and variational formulations avoid high derivatives of the network. Early neural approaches include the deep Ritz method for symmetric energy functionals~\cite{eyu2018deepritz}, weak adversarial networks using learned test functions~\cite{zang2020wan}, and variational PINNs (VPINNs and $hp$-VPINNs) using fixed Legendre test polynomials~\cite{kharazmi2019variational,kharazmi2021hp}, with FastVPINNs~\cite{anandh2024fastvpinns_core,anandh2024fastvpinns} accelerating assembly for incompressible flows up to $\Rey = 200$. Drawing on discontinuous Petrov--Galerkin theory~\cite{demkowicz2010dpg}, subsequent studies replace unweighted weak residuals with discrete dual norms so the loss controls the energy error. These include the deep Fourier residual method~\cite{taylor2023dfr}, robust variational PINNs~\cite{rojas2024robust,vilkha2025tensorial}, least-squares variational optimization~\cite{uriarte2025optimizing}, variationally correct residual regression~\cite{bachmayr2026variationally}, operator preconditioning analyses~\cite{deryck2024operator,hofmann2026hminus1}, and Gauss--Newton Petrov--Galerkin solvers~\cite{schwencke2026beyond}. All of those use dense networks rather than separable factors. For separable networks, one-dimensional quadratures have been applied to symmetric Ritz and energy losses for second-order elliptic and elasticity problems~\cite{wang2022tnn,wang2024tnn,eskin2024separable}, tensor-decomposition Galerkin solvers~\cite{guo2025taps}, and adversarial minimax weak tensor networks~\cite{shao2026watnn}; recent non-separable weak-form Kolmogorov--Arnold network methods include Kim et al.~\cite{kim2026weakkan} and preprints~\cite{batley2026vsna,sadr2026pgkinn}.

Here we combine fixed-test ultra-weak Petrov--Galerkin residuals, boundary-adapted one-dimensional test bases, and dual-norm modal weighting directly with $d$-dimensional SPINNs, targeting non-symmetric, nonlinear, fourth-order, and coupled PDEs without adversarial training. We test the PDE against tensor products of fixed one-dimensional Fourier, sine, and Legendre--Galerkin functions~\cite{shen1994efficient} selected from the boundary conditions along each axis. Integration by parts shifts every spatial derivative of order two or higher onto the analytic test functions, leaving the network differentiated at most once in space. Because both trial and test spaces are separable, linear terms reduce to one-dimensional quadratures and nonlinear fluxes contract sequentially along each axis. Each modal residual is then weighted to approximate a dual norm.

We compare this ultra-weak formulation against the strong formulation and dense Fourier-feature PirateNets across eight problems: 3D+1 Cahn--Hilliard phase separation, 2D lid-driven cavity flow at $\Rey = 1000$, 2D Rayleigh--B\'enard convection at $\Ra \in \{10^4, 10^5, 10^6\}$, 2D+1 forced Kolmogorov flow at $\Rey = 10^4$, and the viscous Burgers, Kuramoto--Sivashinsky (KS), advection--diffusion, and Korteweg--de Vries (KdV) equations. Every matched SPINN comparison holds the parameter count, boundary lifts, optimizer, learning-rate schedule, and iteration count fixed; dense PirateNet baselines match parameter counts and iteration budgets while subsampling collocation points where noted. Section~\ref{sec:method} describes the method, Section~\ref{sec:analysis} analyzes the two collocation properties, Section~\ref{sec:results} reports the experiments, and Section~\ref{sec:conclusions} summarizes the findings and limitations.

\section{Method}
\label{sec:method}

\subsection{Separable trial functions}

Consider a PDE on a tensor-product domain $\Omega = \prod_{i=1}^{d} \Omega_i \subset \R^d$ in divergence form,
\begin{equation}
  \mathcal{N}(u) \equiv \sum_{\alpha} c_\alpha\, \frac{\partial^{|\alpha|} u}{\partial \bx^{\alpha}}
  + \sum_{\beta} \frac{\partial^{|\beta|} \mathcal{F}_\beta(u, \nabla u)}{\partial \bx^{\beta}} = f ,
  \label{eq:general_pde}
\end{equation}
where $\alpha$ and $\beta$ are multi-indices, the first sum holds the linear terms, and the second holds conservative nonlinear terms. Evolution problems $\frac{\partial u}{\partial t} + \mathcal{N}(u) = f$ follow the same form with time as an extra coordinate. A rank-$R$ separable network approximates the solution as
\begin{equation}
  u_\theta(x_1, \dots, x_d) = \sum_{r=1}^{R} \prod_{i=1}^{d} f_{i,r}(x_i;\theta_i),
  \label{eq:spinn}
\end{equation}
where each branch $f_i(\cdot\,;\theta_i): \R \to \R^R$ is a small neural network with parameters $\theta_i$~\cite{cho2023separable}. For nonhomogeneous boundary conditions, we write $u_\theta = u_{\mathrm{lift}} + \tilde u_\theta$, where $u_{\mathrm{lift}}$ is a fixed smooth lifting function and each branch of $\tilde u_\theta$ is multiplied by a smooth envelope vanishing to the required order at the endpoints. Evolution problems on $\Omega \times [0, T]$ ($d+1$ space--time coordinates) advance across consecutive windows $[t_n, t_n + h]$. With scaled time $\tau \in [0, 1]$ and $u^{(n)}$ the state evaluated on the spatial grid at the end of the previous window,
\begin{equation}
  u_\theta(\bx, t_n + h\tau) = u^{(n)}(\bx) + \tau \sum_{r=1}^{R} f_{t,r}(\tau) \prod_{i=1}^{d} f_{i,r}(x_i),
  \label{eq:time_window}
\end{equation}
which matches the initial condition of each window identically while keeping the rank $R$ and parameter count constant across windows.

\subsection{Ultra-weak residual and one-dimensional quadratures}
\label{sec:uw}

On $\Omega = \prod_{i=1}^{d} \Omega_i$, we define separable test functions
\begin{equation}
  \Phi_{\bm}(\bx) = \prod_{i=1}^{d} \phi_{i,m_i}(x_i), \qquad \bm = (m_1,\dots,m_d), \quad 1 \le m_i \le M_i ,
  \label{eq:tensor_test}
\end{equation}
where each one-dimensional family $\{\phi_{i,m}\}$ comes from Table~\ref{tab:basis} according to the boundary condition along axis $i$. Multiplying~\eqref{eq:general_pde} by $\Phi_{\bm}$ and integrating by parts in space moves every linear spatial derivative and every outer flux derivative onto $\Phi_{\bm}$:
\begin{equation}
  r_{\bm}(\theta) = \sum_{\alpha} (-1)^{|\alpha|} c_\alpha \left\langle u_\theta,\, \frac{\partial^{|\alpha|}\Phi_{\bm}}{\partial \bx^{\alpha}} \right\rangle
  + \sum_{\beta} (-1)^{|\beta|} \left\langle \mathcal{F}_\beta(u_\theta,\nabla u_\theta),\, \frac{\partial^{|\beta|}\Phi_{\bm}}{\partial \bx^{\beta}} \right\rangle
  + b_{\bm} - \langle f, \Phi_{\bm} \rangle .
  \label{eq:uw_residual}
\end{equation}
Here $\langle\cdot,\cdot\rangle$ is the $L^2(\Omega)$ inner product, and $b_{\bm}$ holds boundary integrals of prescribed nonhomogeneous boundary data. Equation~\eqref{eq:uw_residual} applies to constant-coefficient divergence-form PDEs whose unknown boundary traces vanish under the boundary-adapted test basis. Prescribed boundary values enter either through $b_{\bm}$ (as in Eq.~\eqref{eq:ldc_uw}) or through integration by parts on the homogeneous correction $\tilde u_\theta = u_\theta - u_{\mathrm{lift}}$ (as in Eq.~\eqref{eq:rb_uw_eng}). First-order time derivatives remain in evolution residuals, while spatial differentiation of the network drops to order $0$ for linear and scalar flux terms and order $1$ for incompressible velocity variables.

\begin{table}[htbp]
\centering
\caption{One-dimensional test functions on $[a,b]$ with length $L = b - a$. $L_m$ denotes the Legendre polynomial of degree $m$ mapped to $[-1,1]$; $m \ge 0$ for polynomial families, $m \ge 1$ for sine modes, and $1 \le m \le N/2$ for periodic grids.}
\label{tab:basis}
\small
\begin{tabular}{@{}lll@{}}
\toprule
Boundary condition & Test functions & Quadrature \\
\midrule
Periodic & $1$, $\cos(2\pi m x/L)$, $\sin(2\pi m x/L)$ & trapezoidal \\
Dirichlet & $\sin(m\pi (x-a)/L)$ or $L_m - L_{m+2}$ & trapezoidal or Gauss--Legendre \\
Neumann & $L_m - \dfrac{m(m+1)}{(m+2)(m+3)}\,L_{m+2}$ & Gauss--Legendre \\[6pt]
Clamped & $L_m - \dfrac{2(2m+5)}{2m+7}\,L_{m+2} + \dfrac{2m+3}{2m+7}\,L_{m+4}$ & Gauss--Legendre \\
\bottomrule
\end{tabular}
\end{table}

The polynomial families in Table~\ref{tab:basis} follow Shen~\cite{shen1994efficient}. The clamped functions satisfy $\phi_m = \frac{\dd\phi_m}{\dd x} = 0$ at both ends, are orthogonal in $\left\langle \frac{\dd^2\phi_j}{\dd x^2}, \frac{\dd^2\phi_k}{\dd x^2} \right\rangle$, and are scaled to unit $L^2$ norm. On a periodic grid with an even number $N$ of points, we include the constant, cosines and sines for $1 \le m < N/2$, and one real Nyquist mode at $m = N/2$ (the cosine on node-centered grids $x_j = jL/N$ or shifted subsampled grids where $\cos(\pi N x_j/L) \ne 0$, and the sine on strictly half-cell-centered grids $x_j = (j + \tfrac12)L/N$). This yields a complete $N \times N$ discrete basis so no grid mode is left unconstrained by the loss.

Because both $u_\theta$ and $\Phi_{\bm}$ factorize across axes, every linear term in~\eqref{eq:uw_residual} reduces to one-dimensional quadratures,
\begin{equation}
  \left\langle u_\theta,\, \frac{\partial^{|\alpha|}\Phi_{\bm}}{\partial \bx^{\alpha}} \right\rangle
  = \sum_{r=1}^{R} \prod_{i=1}^{d} \left( \sum_{q=1}^{N_i} \omega_{i,q}\, f_{i,r}(x_{i,q})\, \frac{\dd^{\alpha_i} \phi_{i,m_i}}{\dd x_i^{\alpha_i}}(x_{i,q}) \right),
  \label{eq:linear_contract}
\end{equation}
with quadrature nodes $x_{i,q}$ and weights $\omega_{i,q}$. Computing all $M^d$ linear residuals without forming an $N^d$ grid costs $O(dNMR + M^d R)$ operations; we use this form directly in 3D+1 Cahn--Hilliard. Nonlinear fluxes are evaluated on the quadrature grid and multiplied sequentially along each axis by precomputed test matrices $\omega_{i,q}\,\frac{\dd^j \phi_{i,m}}{\dd x_i^j}(x_{i,q})$. This costs $O(N^2 M + NM^2)$ operations in 2D and $O(N^3 M + N^2 M^2 + NM^3)$ in 3D.

\subsection{Loss and dual-norm weights}
\label{sec:weights}

Training minimizes the weighted sum of squared modal residuals,
\begin{equation}
  \mathcal{L}(\theta) = \sum_{\bm} w_{\bm}^2\, r_{\bm}(\theta)^2 ,
  \label{eq:uw_loss}
\end{equation}
integrated over Gauss--Legendre nodes in $\tau$ for time-windowed problems. With unit weights ($w_{\bm} = 1$), modes with large differential multipliers dominate the loss. Proposition~\ref{prop:conditioning} shows that for a constant-coefficient linear operator with Fourier multiplier $\lambda(\bk)$, setting $w_{\bk} = |\lambda(\bk)|^-1$ makes~\eqref{eq:uw_loss} equal to the squared $L^2$ error.

We apply this weighting in three forms. For the periodic Poisson equation $-\Delta\psi = \omega$, we set $w_{\bk} = |\bk|^{-1}$ for $\bk \ne \mathbf{0}$ and $w_{\mathbf{0}} = 0$ (zero-mean gauge), so for a given compatible vorticity the loss equals the squared $H^{-1}$ residual norm and the squared $L^2$ velocity error (in the coupled learned $(\omega, \psi)$ system it measures velocity consistency between the two fields). For a time window of length $h$ with scaled operator $\frac{\partial}{\partial \tau} + h\mathcal{N}$, we use the diagonal modal preconditioner
\begin{equation}
  w_{\bk} = \bigl( 1 + h^2 \Lambda(\bk)^2 \bigr)^{-1/2},
  \label{eq:time_weight}
\end{equation}
where $\Lambda(\bk)$ is the linear Fourier multiplier magnitude (with advection linearized around a reference speed where appropriate). Slowly varying modes receive weight near one, while stiff modes scale as $(h\Lambda)^{-1}$. For steady problems with Legendre--Galerkin test functions, we use either diagonal energy-norm weights $w_{\bm} = \|\mathcal{D}\Phi_{\bm}\|_{L^2}^{-1}$ ($\mathcal{D} = \nabla$ for second-order and $\mathcal{D} = \Delta$ for fourth-order operators), which approximate the inverse Gram matrix $G^{-1}$ of the test-space inner product~\cite{rojas2024robust}, or unit weights on $L^2$-normalized test functions. On nonlinear, coupled, and non-orthogonal Legendre problems, these weights act as operator preconditioners rather than exact error identities.

\subsection{Optimization}

All models train in double-precision JAX~\cite{bradbury2018jax} with SOAP~\cite{vyas2024soap} and a cosine learning-rate schedule. In Rayleigh--B\'enard convection, the learning rate stays constant while the Rayleigh number ramps up and decays afterwards. Steady 2D problems finish with L-BFGS-B refinement~\cite{liu1989lbfgs,byrd1995lbfgsb} (SciPy implementation). Evolution problems initialize a fresh network on each time window. Section~\ref{sec:adam} repeats five problems with Adam~\cite{kingma2015adam}.

\section{Two properties of the collocation loss}
\label{sec:analysis}

The strong formulation minimizes a quadrature approximation of $\|\mathcal{N}(u_\theta) - f\|_{L^2(\Omega)}^2$. Two elementary properties explain why this objective degrades for spatial order $p \ge 2$.

\subsection{Wavenumber weighting by the operator}

\begin{proposition}
\label{prop:conditioning}
Let $L$ be a constant-coefficient linear differential operator on $\T^d$ with $L e^{i\bk\cdot\bx} = \lambda(\bk)\, e^{i\bk\cdot\bx}$, and let $K$ be a finite set of wavenumbers on which $\lambda$ does not vanish. For every $e = \sum_{\bk \in K} \hat e_{\bk}\, e^{i\bk\cdot\bx}$,
\begin{equation}
  \|L e\|_{L^2}^2 = \sum_{\bk\in K} |\lambda(\bk)|^2\, |\hat e_{\bk}|^2 ,
  \qquad
  \min_{K}|\lambda|\; \|e\|_{L^2} \le \|L e\|_{L^2} \le \max_{K}|\lambda|\; \|e\|_{L^2},
  \label{eq:prop1_bounds}
\end{equation}
with $\|e\|_{L^2}^2 = \sum_{\bk}|\hat e_{\bk}|^2$, and both bounds are attained. For the weak modal residual $r_{\bk} = \langle L e, e^{i\bk\cdot\bx} \rangle$ and weight $w_{\bk} = |\lambda(\bk)|^-1$,
\begin{equation}
  \sum_{\bk\in K} w_{\bk}^2\, |r_{\bk}|^2 = \|e\|_{L^2}^2 .
  \label{eq:prop1_weighted}
\end{equation}
\end{proposition}

\begin{proof}
The modes $e^{i\bk\cdot\bx}$ are orthonormal eigenfunctions of $L$, so $\widehat{(Le)}_{\bk} = \lambda(\bk)\hat e_{\bk}$ and~\eqref{eq:prop1_bounds} follows from Parseval's identity. Both bounds are attained by single-mode errors at the extrema of $|\lambda|$ on $K$. Substituting $r_{\bk} = \lambda(\bk)\hat e_{\bk}$ and $w_{\bk} = |\lambda(\bk)|^-1$ yields~\eqref{eq:prop1_weighted}.
\end{proof}

For an order-$p$ elliptic or parabolic symbol whose magnitude grows like $|\bk|^p$ with nonvanishing minimum over $K$, the squared operator-space distortion $\kappa_{\mathrm{sq}} = \max_K |\lambda|^2 / \min_K |\lambda|^2$ grows like $k_{\max}^{2p}$ (the same Parseval identity holds for orthonormalized real Fourier modes). On our grids, $\kappa_{\mathrm{sq}}$ reaches $20,737$ on 1D+1 KS, $2,048$ on 2D Poisson velocity coupling, and $42$ on 2D+1 Kolmogorov vorticity (Table~\ref{tab:theory}, Fig.~\ref{fig:theory}(b)). Weighting by~\eqref{eq:prop1_weighted} reduces all three operator-space ratios to $1.0$. While a smaller operator-space ratio does not automatically guarantee an equally conditioned neural Hessian, on the nonlinear KS residual Jacobian evaluated on a broadband field the same diagonal weights cut the leading singular value by a factor of $9.7$ (from $371.0$ to $38.3$).

\subsection{Spectral bandwidth of tanh derivatives}

\begin{proposition}
\label{prop:aliasing}
Let $g(x) = \tanh(\alpha \sin(m x))$ with $\alpha > 0$ and $m \in \mathbb{Z}_{>0}$, and let $\eta_* = \operatorname{arsinh}(\pi/(2\alpha))$. The Fourier coefficients $\hat g_k = \frac{1}{2\pi}\int_0^{2\pi} g(x)\, e^{-ikx}\,\dd x$ vanish unless $k = m j$ with $j$ odd, and
\begin{equation}
  |\hat g_{mj}| = \frac{2}{\alpha\cosh\eta_*}\; e^{-\eta_* |j|}\,\bigl(1 + O(e^{-\delta |j|})\bigr), \qquad j \text{ odd},
  \label{eq:prop2_coeff}
\end{equation}
with $\delta = \operatorname{arsinh}(3\pi/(2\alpha)) - \eta_* > 0$. Consequently the leading envelope of the $p$-th derivative spectrum $E_p(k) = k^{2p}|\hat g_k|^2$ peaks at
\begin{equation}
  k_{\mathrm{peak}} = \frac{p\, m}{\eta_*} .
  \label{eq:prop2_peak}
\end{equation}
\end{proposition}

\begin{proof}
Taking $m = 1$ without loss of generality, $g_1(x) = \tanh(\alpha\sin x)$ satisfies $g_1(x+\pi) = -g_1(x)$, so even modes vanish. Because $\tanh w$ has simple poles of residue one at $w = i\pi(n + \tfrac12)$, the singularities of $g_1(z)$ nearest the real axis are simple poles at $z = \pm i\eta_*$ and $z = \pi \pm i\eta_*$ with residues $\pm(\alpha\cosh\eta_*)^{-1}$, while the next row lies at $\operatorname{Im} z = \pm\eta_2$ with $\eta_2 = \operatorname{arsinh}(3\pi/(2\alpha))$. Shifting the integration contour for $\hat g_k$ ($k > 0$) across the first two rows of poles to $\operatorname{Im} z = -\eta'$ with $\eta_2 < \eta' < \operatorname{arsinh}(5\pi/(2\alpha))$ cancels the vertical segments by periodicity and leaves~\eqref{eq:prop2_coeff} by the residue theorem; $k < 0$ follows by conjugation. Multiplying by $(ik)^p$ gives the continuous spectral envelope $k^{2p}e^{-2\eta_* k/m}$, whose maximum lies at $k = pm/\eta_*$ (the nearest discrete odd harmonic $mj$ attains the discrete peak).
\end{proof}

\begin{figure}[htbp]
  \centering
  \includegraphics[width=\textwidth]{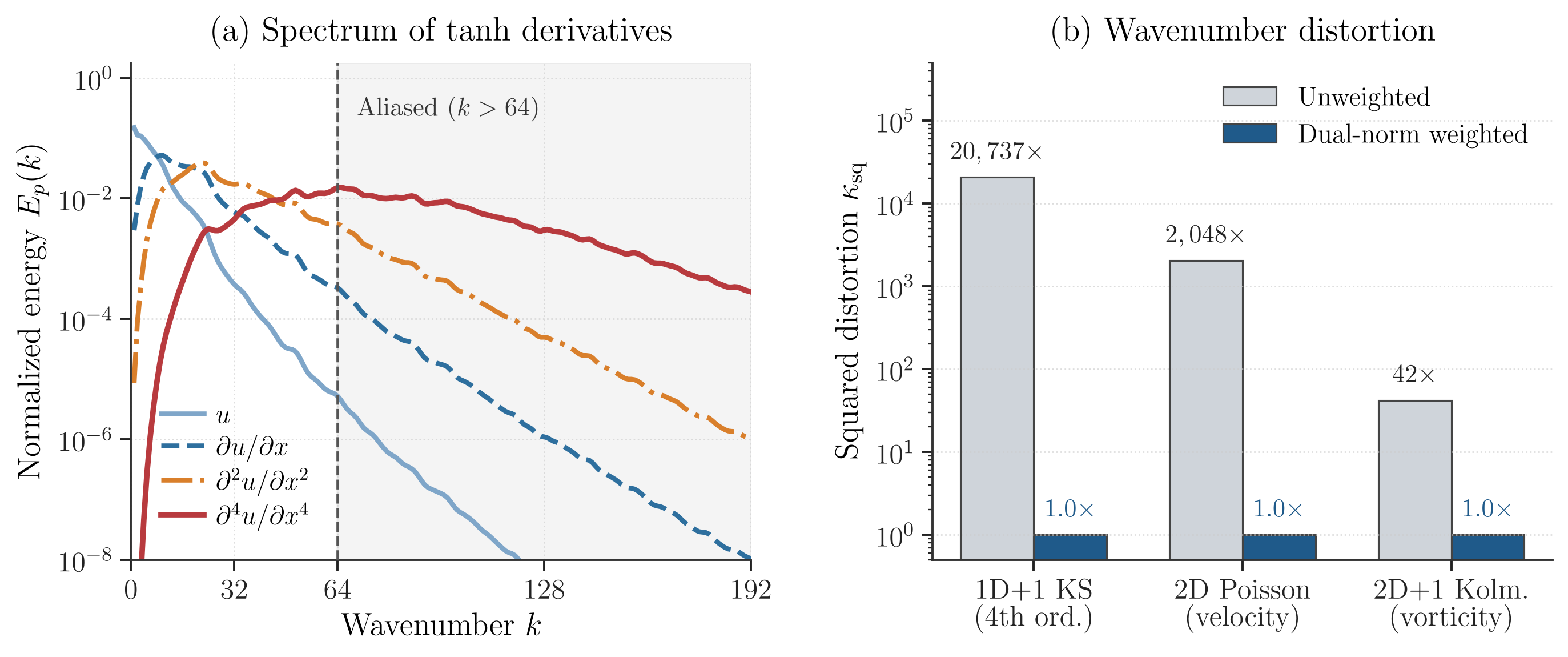}
  \caption{Checks of the two collocation failure mechanisms. (a) Normalized spectral energy of a two-hidden-layer $\tanh$ network ($s = 2$, $2048$-point grid, $16$-draw average); the shaded region lies above $k = 64$. (b) Squared wavenumber distortion $\kappa_{\mathrm{sq}}$ across three PDEs before and after dual-norm weighting.}
  \label{fig:theory}
\end{figure}

For large $\alpha$, $k_{\mathrm{peak}} \approx 2 p m \alpha / \pi$. High-order derivatives push energy past the collocation Nyquist limit $N/2$ even when $u_\theta$ is well resolved. To verify this in a full network branch, we drew $16$ random two-hidden-layer $\tanh$ networks on Fourier inputs $k = 1, \dots, 24$ with Glorot weights multiplied by a dimensionless scale $s$ and evaluated their derivatives on $2048$ points, normalizing each derivative order separately to unit total energy (Table~\ref{tab:theory}, Fig.~\ref{fig:theory}(a)). At $s = 2$, less than $0.004\%$ of the energy of $u$ lies above $k = 64$ (the Nyquist limit of $N = 128$), compared with $61.56\%$ for $\frac{\partial^4 u}{\partial x^4}$. The ultra-weak formulation uses only $p = 0$ or $p = 1$ in space. Note that eliminating high spatial derivatives removes derivative aliasing, though nonlinear products (e.g., $u^3$, $u\omega$) still require adequate quadrature resolution.

\begin{table}[htbp]
\centering
\caption{Numerical checks of Propositions~\ref{prop:conditioning} and~\ref{prop:aliasing}. Spectral fractions above $k = 64$ (the Nyquist limit of $N = 128$) are averaged over $16$ random two-hidden-layer $\tanh$ networks on a $2048$-point grid.}
\label{tab:theory}
\resizebox{\textwidth}{!}{%
\begin{tabular}{@{}lll@{}}
\toprule
Result & Diagnostic & Measured value \\
\midrule
Prop.~\ref{prop:conditioning}: Squared distortion $\kappa_{\mathrm{sq}}$ & 1D+1 KS / 2D Poisson / 2D+1 Kolm. (unweighted $\to$ weighted) & $20,737\times$ / $2,048\times$ / $42\times \to 1.0\times$ \\
Prop.~\ref{prop:conditioning}: Nonlinear KS Jacobian & Leading singular value $s_{\max}$; high/low-freq. ratio & $371.0 \to 38.3$ ($9.7\times$); $1.116 \to 0.572$ \\
Prop.~\ref{prop:conditioning}: $H^{-1}$ Poisson identity & Relative velocity-norm error on $\T^2$ & $7.32\times 10^{-16}$ \\
\midrule
Prop.~\ref{prop:aliasing}: Energy above $k = 64$ & $s = 1$ ($p = 0, 1, 2, 4$); mean $\bar{k}$ & $9.3\times 10^{-6}\% \to 0.0010\% \to 0.026\% \to 2.54\%$ ($\bar{k}: 5.0 \to 32.0$) \\
Prop.~\ref{prop:aliasing}: Energy above $k = 64$ & $s = 2$ ($p = 0, 1, 2, 4$); mean $\bar{k}$ & $0.0037\% \to 0.31\% \to 5.05\% \to 61.56\%$ ($\bar{k}: 6.0 \to 78.5$) \\
Prop.~\ref{prop:aliasing}: Energy above $k = 64$ & $s = 3$ ($p = 0, 1, 2, 4$); mean $\bar{k}$ & $0.0569\% \to 3.49\% \to 29.35\% \to 93.33\%$ ($\bar{k}: 7.1 \to 140.0$) \\
\bottomrule
\end{tabular}%
}
\end{table}

\section{Numerical experiments}
\label{sec:results}

\subsection{Experimental setup}

\begin{figure}[htbp]
  \centering
  \includegraphics[width=\textwidth]{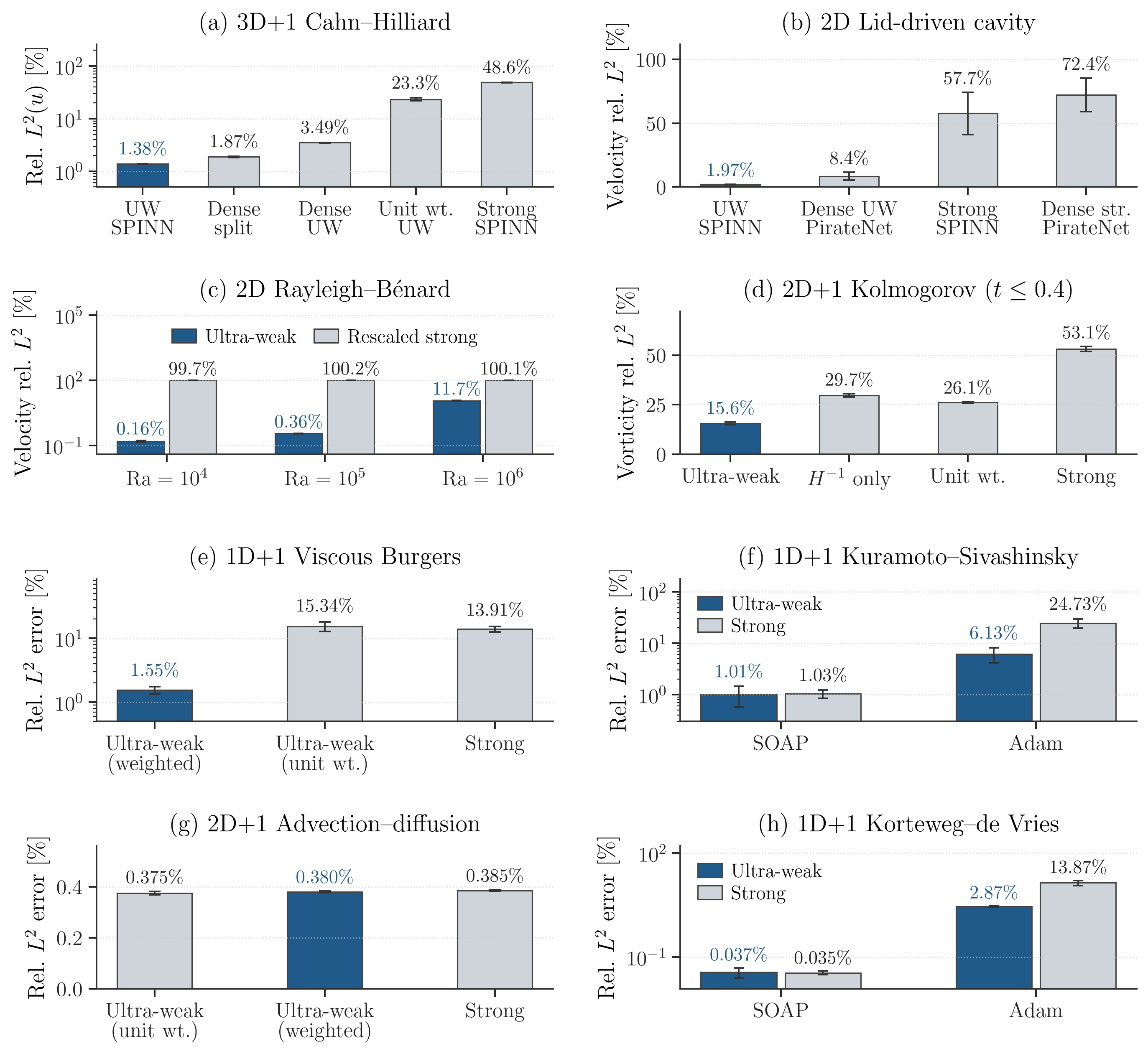}
  \caption{Relative $L^2$ errors across all eight problems (mean $\pm$ std over three initializations). Steel blue marks the ultra-weak formulation and gray marks baselines and ablations. Panels (a)--(e) and (g) use SOAP; panels (f) and (h) compare SOAP and Adam.}
  \label{fig:summary}
\end{figure}

Each benchmark compares the ultra-weak and strong formulations using identical separable networks, parameter counts, boundary lifts, quadrature nodes, optimizers, learning-rate schedules, and iteration counts. Steady 2D problems use modified multilayer perceptrons~\cite{wang2021understanding} with three hidden $\tanh$ layers on coordinate and eight-frequency trigonometric inputs. Evolution problems use plain two-hidden-layer multilayer perceptrons. Table~\ref{tab:config} in the appendix lists all architectural, quadrature, iteration, and learning-rate settings. Each configuration runs from three random initializations. We report mean $\pm$ population standard deviation of the relative $L^2$ error against independent classical reference solutions used solely for evaluation. Table~\ref{tab:summary} and Fig.~\ref{fig:summary} summarize all eight problems.

\begin{table}[htbp]
\centering
\caption{Relative $L^2$ error (\%) across all eight problems under SOAP (mean $\pm$ std over three initializations, matched parameter counts and iteration counts). Order lists the highest spatial derivative taken by automatic differentiation (ultra-weak / strong). On Rayleigh--B\'enard ($\Ra = 10^5$), Strong reports the $\kappa$-rescaled strong baseline; all $27$ unweighted, rescaled, and GradNorm strong runs collapse to a near-conducting state. Korteweg--de Vries uses unit weights. Bold marks the lower mean error in each row.}
\label{tab:summary}
\resizebox{\textwidth}{!}{%
\begin{tabular}{@{}llccccc@{}}
\toprule
Problem & Field & Iterations & Parameters & Order & Ultra-weak & Strong \\
\midrule
3D+1 Cahn--Hilliard & $u$ & $12{,}000$ & 18,028 & 0 / 4 & $\mathbf{1.38 \pm 0.02}$ & $48.64 \pm 0.33$ \\
Lid-driven cavity, $\Rey = 1000$ & $(u,v)$ & $20{,}000 + 1500$ & 15,192 & 1 / 4 & $\mathbf{1.97 \pm 0.28}$ & $57.73 \pm 16.60$ \\
Rayleigh--B\'enard, $\Ra = 10^5$ & $(u,v)$ & $20{,}000 + 1500$ & 22,576 & (1, 0) / (4, 2) & $\mathbf{0.36 \pm 0.00}$ & $100.22 \pm 0.13$ \\
 & $T$ & & & & $\mathbf{0.09 \pm 0.01}$ & $48.38 \pm 0.14$ \\
Kolmogorov flow, $\Rey = 10^4$, $t \le 0.4$ & $\omega$ & $12{,}000$ & 27,316 & 1 / 2 & $\mathbf{15.62 \pm 0.61}$ & $53.11 \pm 1.20$ \\
Viscous Burgers & $u$ & $20{,}000$ & 4,480 & 0 / 2 & $\mathbf{1.55 \pm 0.21}$ & $13.91 \pm 1.44$ \\
Kuramoto--Sivashinsky & $u$ & $60{,}000$ & 4,128 & 0 / 4 & $\mathbf{1.01 \pm 0.44}$ & $1.03 \pm 0.19$ \\
Advection--diffusion, $\mathrm{Pe} = 5000$ & $c$ & $7200$ & 7,248 & 0 / 2 & $\mathbf{0.380 \pm 0.003}$ & $0.385 \pm 0.003$ \\
Korteweg--de Vries & $u$ & $10{,}000$ & 5,080 & 0 / 3 & $0.037 \pm 0.012$ & $\mathbf{0.035 \pm 0.004}$ \\
\bottomrule
\end{tabular}%
}
\end{table}

We measured SOAP step wall-clock times on one Apple M4 Pro CPU for five problems. The ultra-weak formulation is faster per step on four of them: $0.82$ versus $2.39$~ms on the cavity, $0.41$ versus $0.77$~ms on Kuramoto--Sivashinsky, $0.60$ versus $1.03$~ms on Korteweg--de Vries, and $0.51$ versus $0.94$~ms on Burgers. On advection--diffusion it takes $2.17$ versus $1.37$~ms ($1.6\times$ slower) because it contracts $96 \times 96$ modes.

\subsection{3D+1 Cahn--Hilliard equation}
\label{sec:ch3d}

We first test fourth-order phase separation in three spatial dimensions plus time. On $\T^3 = [0, 2\pi)^3$ over $t \in [0, 0.25]$ with $\varepsilon = 0.15$, the Cahn--Hilliard equation~\cite{cahn1958free} reads
\begin{equation}
  \frac{\partial u}{\partial t} + \Delta(u - u^3) + \varepsilon^2 \Delta^2 u = 0 .
  \label{eq:ch3d_pde}
\end{equation}
The initial condition sums six oblique Fourier modes with zero mean ($|u_0| \le 0.76$). By $t = 0.25$ the field forms bicontinuous domains ($|u| \le 0.88$) and the Ginzburg--Landau free energy $\mathcal{E}(t) = \int_{\T^3} (\tfrac14(u^2 - 1)^2 + \tfrac12 \varepsilon^2 |\nabla u|^2)\,\dd\bx$ drops by $34.2\%$. A dealiased $64^3$ Fourier pseudospectral integrating-factor RK4 solver ($\Delta t = 2.5 \times 10^{-4}$) provides the reference. It agrees with a $96^3$ solve ($\Delta t = 1.25 \times 10^{-4}$) to $3.37\times 10^{-6}$ on the $32^3$ evaluation grid.

We march $10$ windows ($h = 0.025$, $Q_t = 4$, $1200$ SOAP steps per window, $18{,}028$ parameters, rank $48$) and test against all $32^3$ real Fourier modes:
\begin{equation}
  r_{\bk} = \left\langle \frac{\partial u}{\partial t}, \Phi_{\bk} \right\rangle
  + \bigl(-|\bk|^2 + \varepsilon^2 |\bk|^4\bigr)\langle u, \Phi_{\bk} \rangle
  + |\bk|^2 \langle u^3, \Phi_{\bk} \rangle = 0,
  \label{eq:ch3d_uw}
\end{equation}
with weights $w_{\bk} = \bigl(1 + (h|\bk|^2)^2 + (h\varepsilon^2 |\bk|^4)^2\bigr)^{-1/2}$. The network requires no spatial derivatives, whereas the strong formulation computes $13$ fourth-order derivative arrays. Linear projections use the one-dimensional quadrature~\eqref{eq:linear_contract} (matching direct 3D projection to $5.61\times 10^{-16}$), and the cubic term contracts sequentially along each axis.

\begin{figure}[htbp]
  \centering
  \includegraphics[width=\textwidth]{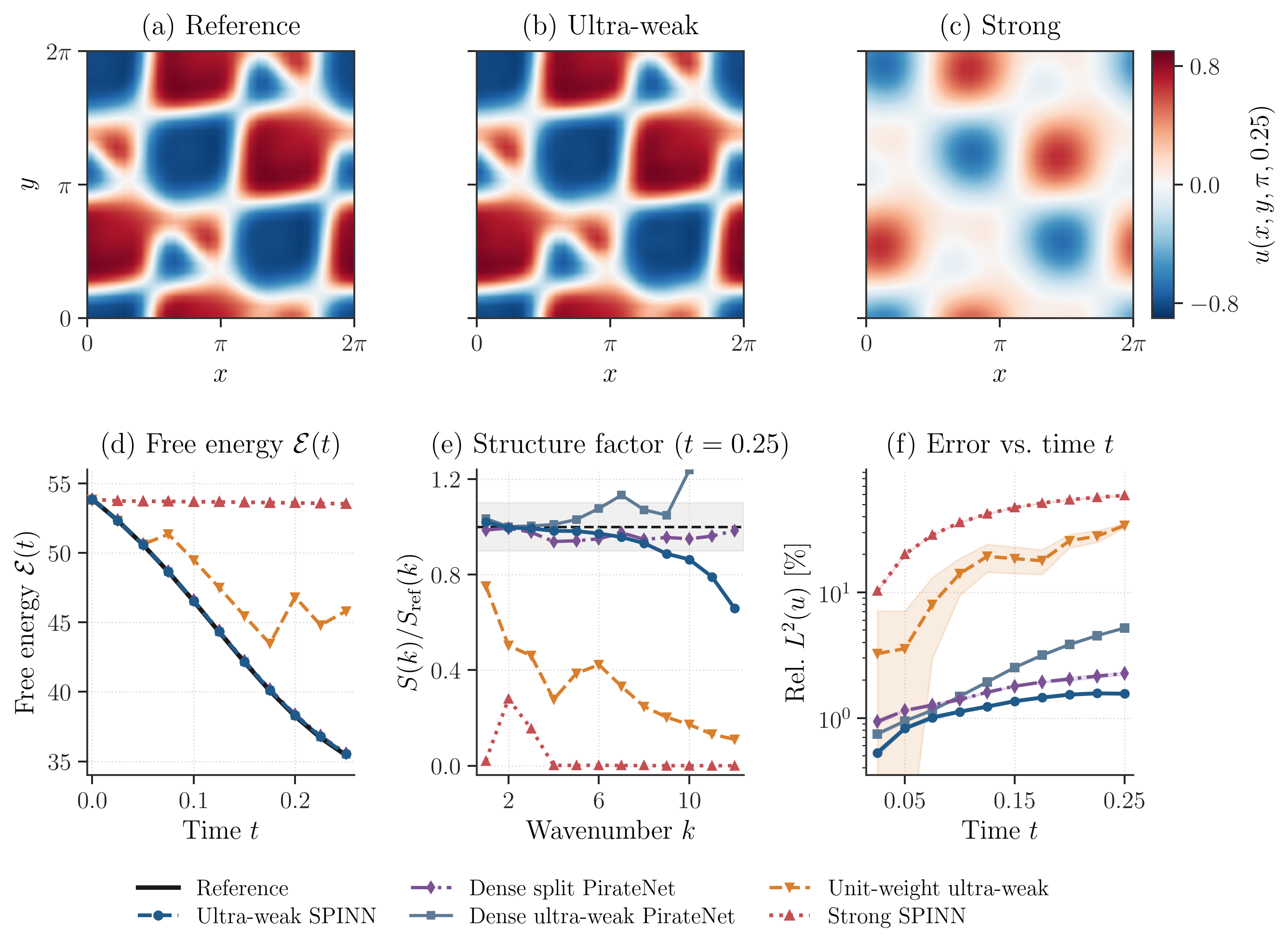}
  \caption{3D+1 Cahn--Hilliard phase separation at $\varepsilon = 0.15$. (a)--(c) Mid-plane slices $u(x, y, \pi, 0.25)$ of the $64^3$ reference, ultra-weak ($1.56\%$ end error), and strong ($58.98\%$) solutions. (d) Free energy $\mathcal{E}(t)$. (e) Structure factor ratio $S(k)/S_{\mathrm{ref}}(k)$ at $t = 0.25$. (f) Relative $L^2(u)$ error versus time across the ten time windows.}
  \label{fig:ch3d}
\end{figure}

Figure~\ref{fig:ch3d} and Table~\ref{tab:arch_decoupling} compare five matched ${\approx}18{,}050$-parameter models, all trained for the same $12{,}000$ SOAP steps ($10$ windows $\times$ $1200$ steps). The weighted ultra-weak formulation reaches $1.38 \pm 0.02\%$ full-trajectory error ($1.56 \pm 0.01\%$ at $t = 0.25$). It tracks monotone free-energy decay to $0.25 \pm 0.00\%$, keeps the maximum absolute drift in the spatial mean below $1.70\times 10^{-4}$, and matches the 3D isotropic structure factor $S(k)$ to $0.42 \pm 0.01\%$. The strong formulation remains at $48.64 \pm 0.33\%$ ($35.4\times$ higher). Removing the weights degrades the ultra-weak error to $23.30 \pm 1.37\%$ ($16.9\times$ higher) with non-monotone free energy. The separable ultra-weak model also beats dense Fourier-feature PirateNets trained for the same $12{,}000$ SOAP steps in split $(u,\mu)$ form ($1.87 \pm 0.04\%$, $1024$ collocation points per step) and in ultra-weak form ($3.49 \pm 0.02\%$, $16^3 \times 4$ quadrature). Because the separable network evaluates one-dimensional branches rather than every point of a 4D grid ($3N + Q_t = 100$ branch evaluations versus $N^3 Q_t = 131{,}072$ dense evaluations on $32^3 \times 4$), it trains directly on the full $32^3 \times 4$ quadrature grid without subsampling.

\subsection{Lid-driven cavity}
\label{sec:ldc}

We solve the steady 2D incompressible Navier--Stokes equations on $\Omega = (0,1)^2$ at $\Rey = 1000$ ($\nu = 10^{-3}$). In streamfunction variables, $u = \frac{\partial \psi}{\partial y}$, $v = -\frac{\partial \psi}{\partial x}$, $\omega = -\Delta\psi$, and
\begin{equation}
  \nu \Delta^2 \psi + u\,\frac{\partial \omega}{\partial x} + v\,\frac{\partial \omega}{\partial y} = 0 \quad \text{in } \Omega .
  \label{eq:ldc_pde}
\end{equation}
Three walls are stationary ($\psi = \frac{\partial \psi}{\partial n} = 0$), and the top lid moves with the corner-regularized profile $f_{\mathrm{lid}}(x) = (1 - \cosh(50(x - \tfrac12))/\cosh 25)^2$. A fourth-order finite-difference Newton solver on a $129 \times 129$ grid provides the reference (within $0.57\%$ velocity difference of $257 \times 257$).

Testing~\eqref{eq:ldc_pde} against $32 \times 32$ clamped Shen functions with unit weights yields
\begin{equation}
  \nu \langle \psi, \Delta^2\Phi_{ij}\rangle
  + \nu \int_0^1 f_{\mathrm{lid}}(x)\, \frac{\partial^2 \Phi_{ij}}{\partial y^2}(x,1)\,\dd x
  + \left\langle v^2 - u^2,\, \frac{\partial^2 \Phi_{ij}}{\partial x \partial y} \right\rangle
  + \left\langle u v,\, \frac{\partial^2 \Phi_{ij}}{\partial x^2} - \frac{\partial^2 \Phi_{ij}}{\partial y^2} \right\rangle = 0 .
  \label{eq:ldc_uw}
\end{equation}
The network is differentiated once in space rather than four times, and the lid velocity enters through a precomputed 1D boundary integral. Both formulations use $15{,}192$ parameters, an $80 \times 80$ Gauss--Legendre (GL) grid, $20{,}000$ SOAP steps, and $1500$ L-BFGS-B steps. We also test $24{,}000$-parameter velocity--pressure strong baselines on a $64 \times 64$ grid both directly at $\Rey = 1000$ and with staged $\Rey \in \{100, 400, 1000\}$.

\begin{figure}[htbp]
  \centering
  \includegraphics[width=\textwidth]{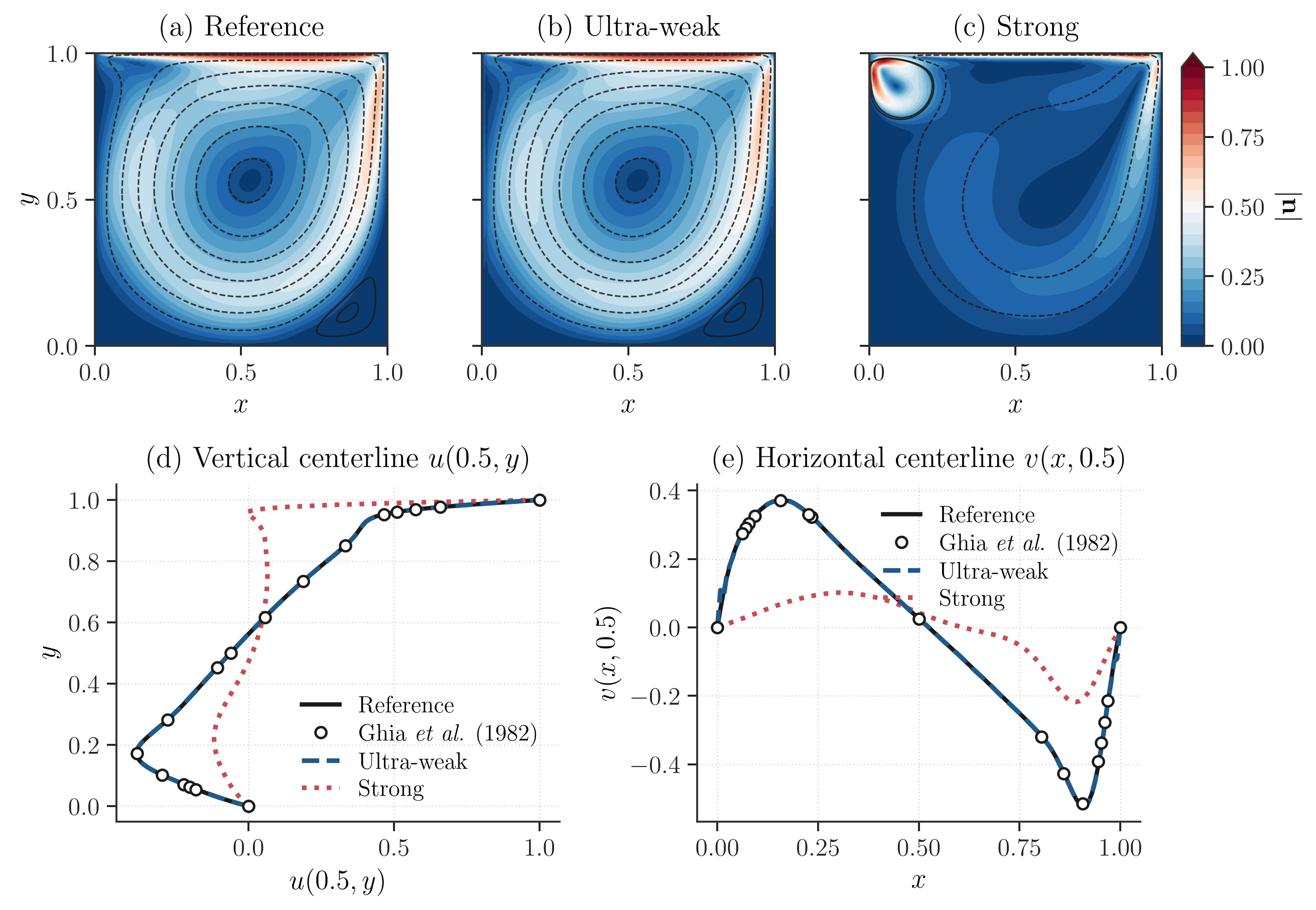}
  \caption{Lid-driven cavity at $\Rey = 1000$. (a)--(c) Velocity magnitude and streamlines of the reference, ultra-weak, and strong solutions. (d), (e) Centerline velocities compared with Ghia et al.~\cite{ghia1982high}.}
  \label{fig:ldc}
\end{figure}

Table~\ref{tab:ldc} and Fig.~\ref{fig:ldc} show the results. Without Reynolds-number continuation, the ultra-weak formulation reaches $1.97 \pm 0.28\%$ velocity error ($2.95 \pm 0.29\%$ before L-BFGS-B) and captures the lower-right secondary eddy. Its streamfunction minimum is $-0.1177$ (reference $-0.1178$). Relative to the classical discontinuous-lid benchmark of Ghia et al.~\cite{ghia1982high} (which serves as contextual validation alongside our regularized-lid reference), the centerline velocities agree to $0.53 \pm 0.16\%$ in $u$ and $2.07 \pm 0.14\%$ in $v$. The strong biharmonic formulation stops at $57.73 \pm 16.60\%$ ($29.3\times$ higher), and both velocity--pressure baselines stay above $84\%$.

\begin{table}[htbp]
\centering
\caption{Lid-driven cavity at $\Rey = 1000$ in streamfunction ($\psi$) or velocity--pressure ($u,v,p$) variables ($20{,}000$ SOAP + $1500$ L-BFGS-B steps, three initializations). All error columns report relative $L^2$ error (\%).}
\label{tab:ldc}
\small
\begin{tabular}{@{}lccccc@{}}
\toprule
Formulation & Parameters & $(u,v)$ (\%) & $\psi$ (\%) & Ghia $u$ (\%) & Ghia $v$ (\%) \\
\midrule
Ultra-weak, $\psi$ & 15,192 & $\mathbf{1.97 \pm 0.28}$ & $\mathbf{0.26 \pm 0.19}$ & $\mathbf{0.53 \pm 0.16}$ & $\mathbf{2.07 \pm 0.14}$ \\
Strong, $\psi$ & 15,192 & $57.73 \pm 16.60$ & $54.75 \pm 15.22$ & $41.92 \pm 20.10$ & $52.91 \pm 16.14$ \\
Strong, $(u,v,p)$ & 24,000 & $85.24 \pm 0.35$ & -- & $56.87 \pm 2.20$ & $97.55 \pm 0.58$ \\
Strong, $(u,v,p)$, staged $\Rey$ & 24,000 & $84.34 \pm 0.04$ & -- & $55.28 \pm 1.59$ & $95.98 \pm 0.43$ \\
\bottomrule
\end{tabular}
\end{table}

\subsection{Rayleigh--B\'enard convection}
\label{sec:rb}

We solve the steady 2D Boussinesq equations in a $2 \times 1$ rectangle $\Omega = (0,2)\times(0,1)$ at $\Pran = 0.71$ and $\Ra \in \{10^4, 10^5, 10^6\}$, all well above the classical infinite-layer onset $\Ra_c \approx 1708$~\cite{chandrasekhar1961hydrodynamic}. With $\nu = (\Pran/\Ra)^{1/2}$ and $\kappa = (\Ra\,\Pran)^{-1/2}$,
\begin{equation}
  \nu \Delta^2\psi + u\,\frac{\partial \omega}{\partial x} + v\,\frac{\partial \omega}{\partial y} - \frac{\partial T}{\partial x} = 0,
  \qquad
  u\,\frac{\partial T}{\partial x} + v\,\frac{\partial T}{\partial y} - \kappa \Delta T = 0
  \quad \text{in } \Omega .
  \label{eq:boussinesq}
\end{equation}
All walls are no-slip, sidewalls are adiabatic, the top wall has $T = 0$, and the bottom wall has $T(x,0) = 1 - 0.05\cos(\pi x)$ to select two counter-rotating rolls with a rising central plume. The Nusselt number $\Nu$ is defined as the average of the mean bottom- and top-wall conductive fluxes, $\Nu = \tfrac14 \int_0^2 \bigl(-\frac{\partial T}{\partial y}(x,0) - \frac{\partial T}{\partial y}(x,1)\bigr)\,\dd x$. Reference solutions come from a finite-difference Newton solver with Rayleigh-number continuation on $257 \times 129$ ($\Ra \le 10^5$) and $513 \times 257$ ($\Ra = 10^6$) grids (flux balance within $0.13\%$, velocity grid-refinement difference up to $0.49\%$ at $\Ra = 10^6$).

Writing $T = T_{\mathrm{lift}} + \tilde T$ with $T_{\mathrm{lift}}(x,y) = (1 - 0.05\cos(\pi x))(1 - y)$ gives $\frac{\partial^2 T_{\mathrm{lift}}}{\partial y^2} = 0$ and homogeneous Dirichlet traces $\tilde T(x,0) = \tilde T(x,1) = 0$. Testing momentum against $40 \times 32$ clamped functions $\Psi$ and temperature against $40 \times 32$ Neumann $\times$ Dirichlet functions $\Theta$ on a $96 \times 64$ Gauss--Legendre grid with diagonal energy-norm weights yields
\begin{align}
  &\nu\langle \psi, \Delta^2\Psi \rangle
  + \left\langle v^2 - u^2,\, \frac{\partial^2 \Psi}{\partial x \partial y} \right\rangle
  + \left\langle uv,\, \frac{\partial^2 \Psi}{\partial x^2} - \frac{\partial^2 \Psi}{\partial y^2} \right\rangle
  + \left\langle T,\, \frac{\partial \Psi}{\partial x} \right\rangle = 0, \label{eq:rb_uw_mom} \\
  &-\left\langle T,\, u\,\frac{\partial \Theta}{\partial x} + v\,\frac{\partial \Theta}{\partial y} \right\rangle
  - \kappa\left\langle T,\, \frac{\partial^2 \Theta}{\partial x^2} \right\rangle
  - \kappa\left\langle \tilde T,\, \frac{\partial^2 \Theta}{\partial y^2} \right\rangle = 0 . \label{eq:rb_uw_eng}
\end{align}
Because $\tilde T = \Theta = 0$ on $y \in \{0,1\}$ and $\frac{\partial T}{\partial x} = \frac{\partial \Theta}{\partial x} = 0$ on $x \in \{0,2\}$, all boundary terms from integration by parts vanish identically. Spatial differentiation orders drop from $(4,2)$ to $(1,0)$. All models use $22{,}576$ parameters, $6000$ ramp steps ($\Ra: 1500 \to \Ra_{\mathrm{target}}$), $14{,}000$ hold steps, and $1500$ L-BFGS-B steps.

\begin{figure}[htbp]
  \centering
  \includegraphics[width=\textwidth]{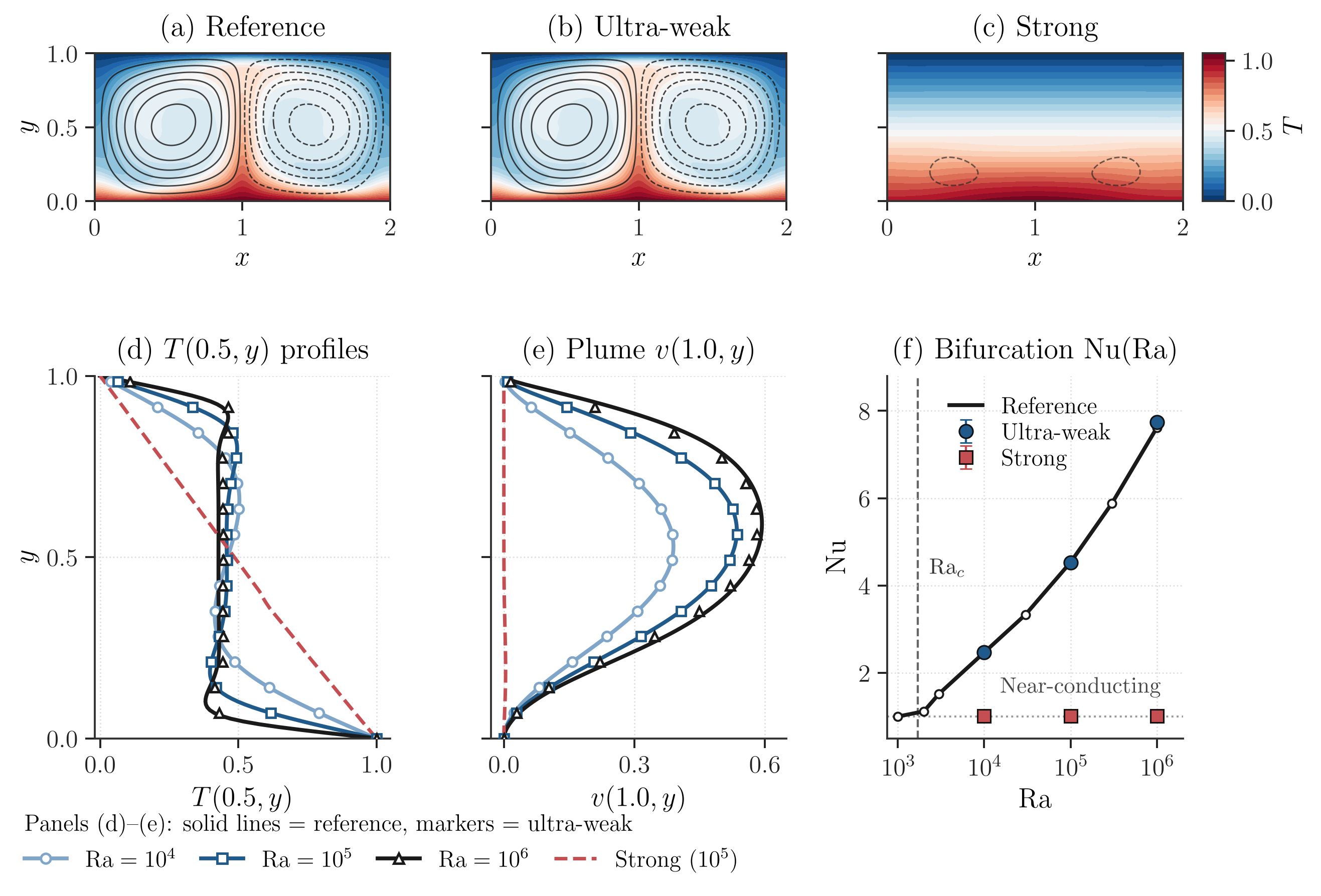}
  \caption{Rayleigh--B\'enard convection in a $2 \times 1$ rectangle. (a)--(c) Temperature and streamlines at $\Ra = 10^5$ for the reference, ultra-weak, and strong solutions. (d) Vertical temperature profiles $T(0.5, y)$ showing thermal boundary-layer thinning across $\Ra = 10^4, 10^5, 10^6$. (e) Rising plume velocity $v(1.0, y)$ across $\Ra$. (f) Bifurcation curve $\Nu(\Ra)$; the dashed vertical line marks the classical infinite-layer threshold $\Ra_c \approx 1708$.}
  \label{fig:rb}
\end{figure}

Table~\ref{tab:rb} and Fig.~\ref{fig:rb} summarize the sweep. At $\Ra = 10^4$ and $10^5$, the ultra-weak formulation matches the convective branch to $0.16 \pm 0.02\%$ and $0.36 \pm 0.00\%$ velocity difference against the finite-difference reference and $< 0.06\%$ Nusselt error. At $\Ra = 10^6$, where thin boundary layers and secondary corner eddies form, the Nusselt error stays at $1.69 \pm 0.24\%$ while velocity error rises to $11.75 \pm 0.09\%$ inside the corner eddies. By contrast, all $27$ strong runs (three initializations each for unweighted, $\kappa$-rescaled, and gradient-norm-balanced GradNorm losses across the three Rayleigh numbers) collapse onto the near-conducting state ($\Nu \approx 1.00$--$1.02$, ${\approx}100\%$ velocity error) even though their collocation loss falls below $10^{-6}$.

\begin{table}[htbp]
\centering
\caption{Rayleigh--B\'enard convection in a $2 \times 1$ rectangle ($20{,}000$ SOAP + $1500$ L-BFGS-B steps, $22{,}576$ parameters, three initializations). Field errors and $\Nu$ error are reported in percent (\%); $\Nu$ is dimensionless. All $27$ unweighted, $\kappa$-rescaled, and GradNorm strong runs collapse to a near-conducting state ($\Nu \approx 1.00$--$1.02$).}
\label{tab:rb}
\resizebox{\textwidth}{!}{%
\begin{tabular}{@{}llccccc@{}}
\toprule
$\Ra$ ($\Nu$ ref.) & Formulation & $(u,v)$ (\%) & $T$ (\%) & $\psi$ (\%) & $\Nu$ & $\Nu$ error (\%) \\
\midrule
$10^4$ (2.469) & Ultra-weak & $\mathbf{0.16 \pm 0.02}$ & $\mathbf{0.03 \pm 0.00}$ & $\mathbf{0.02 \pm 0.00}$ & $2.470 \pm 0.000$ & $\mathbf{0.01 \pm 0.00}$ \\
 & Rescaled strong & $99.66 \pm 0.28$ & $37.35 \pm 0.19$ & $99.46 \pm 0.36$ & $1.002 \pm 0.001$ & $59.41 \pm 0.05$ \\
\midrule
$10^5$ (4.532) & Ultra-weak & $\mathbf{0.36 \pm 0.00}$ & $\mathbf{0.09 \pm 0.01}$ & $\mathbf{0.09 \pm 0.00}$ & $4.529 \pm 0.000$ & $\mathbf{0.05 \pm 0.00}$ \\
 & Rescaled strong & $100.22 \pm 0.13$ & $48.38 \pm 0.14$ & $100.16 \pm 0.11$ & $1.001 \pm 0.001$ & $77.91 \pm 0.01$ \\
\midrule
$10^6$ (7.613) & Ultra-weak & $\mathbf{11.75 \pm 0.09}$ & $\mathbf{11.29 \pm 0.15}$ & $\mathbf{5.62 \pm 0.04}$ & $7.742 \pm 0.018$ & $\mathbf{1.69 \pm 0.24}$ \\
 & Rescaled strong & $100.15 \pm 0.04$ & $52.48 \pm 0.07$ & $100.09 \pm 0.04$ & $1.002 \pm 0.002$ & $86.84 \pm 0.02$ \\
\bottomrule
\end{tabular}%
}
\end{table}

\subsection{Forced Kolmogorov flow}
\label{sec:kolm}

We solve the 2D+1 incompressible Navier--Stokes equations on $\T^2 = [0,1)^2$ over $t \in [0, 0.8]$ at $\nu = 10^{-4}$ ($\Rey = 10^4$):
\begin{equation}
  \frac{\partial \omega}{\partial t} + u\,\frac{\partial \omega}{\partial x} + v\,\frac{\partial \omega}{\partial y} - \nu \Delta \omega = f,
  \qquad -\Delta \psi = \omega,
  \qquad u = \frac{\partial \psi}{\partial y}, \quad v = -\frac{\partial \psi}{\partial x},
  \label{eq:kolm_pde}
\end{equation}
with forcing $f(y) = -8\pi\cos(4\pi y)$. The $256 \times 256$ pseudospectral reference of Wang et al.~\cite{wang2025gradient} is restricted to $96 \times 96$ points $x_j = \frac{1}{512} + j/96$ (preserving the $256 \times 256$ cell-center offset, on which the Nyquist cosine remains nonzero). We march $20$ windows ($h = 0.04$, $600$ SOAP steps per window, $27{,}316$ parameters) and test against all $96 \times 96$ real Fourier modes:
\begin{align}
  r_{\bk}^{(\omega)} &= \left\langle \frac{\partial \omega}{\partial t}, \Phi_{\bk} \right\rangle - \left\langle u\omega, \frac{\partial \Phi_{\bk}}{\partial x} \right\rangle - \left\langle v\omega, \frac{\partial \Phi_{\bk}}{\partial y} \right\rangle + \nu |\bk|^2 \langle \omega, \Phi_{\bk} \rangle - \langle f, \Phi_{\bk} \rangle, \nonumber \\
  r_{\bk}^{(\psi)} &= \langle \omega, \Phi_{\bk} \rangle - |\bk|^2 \langle \psi, \Phi_{\bk} \rangle .
  \label{eq:kolm_uw}
\end{align}
We weight $r_{\bk}^{(\psi)}$ by $|\bk|^{-1}$ for $\bk \ne \mathbf{0}$ and $0$ at $\bk = \mathbf{0}$ (zero-mean streamfunction gauge; mean vorticity vanishes by periodicity and forcing), scaled by a factor of two in the loss, and weight $r_{\bk}^{(\omega)}$ by $w_{\bk}^{(\omega)} = \bigl(1 + (\tfrac12 h u_{\mathrm{rms}} |\bk|)^2 + (h\nu|\bk|^2)^2\bigr)^{-1/2}$.

\begin{figure}[htbp]
  \centering
  \includegraphics[width=\textwidth]{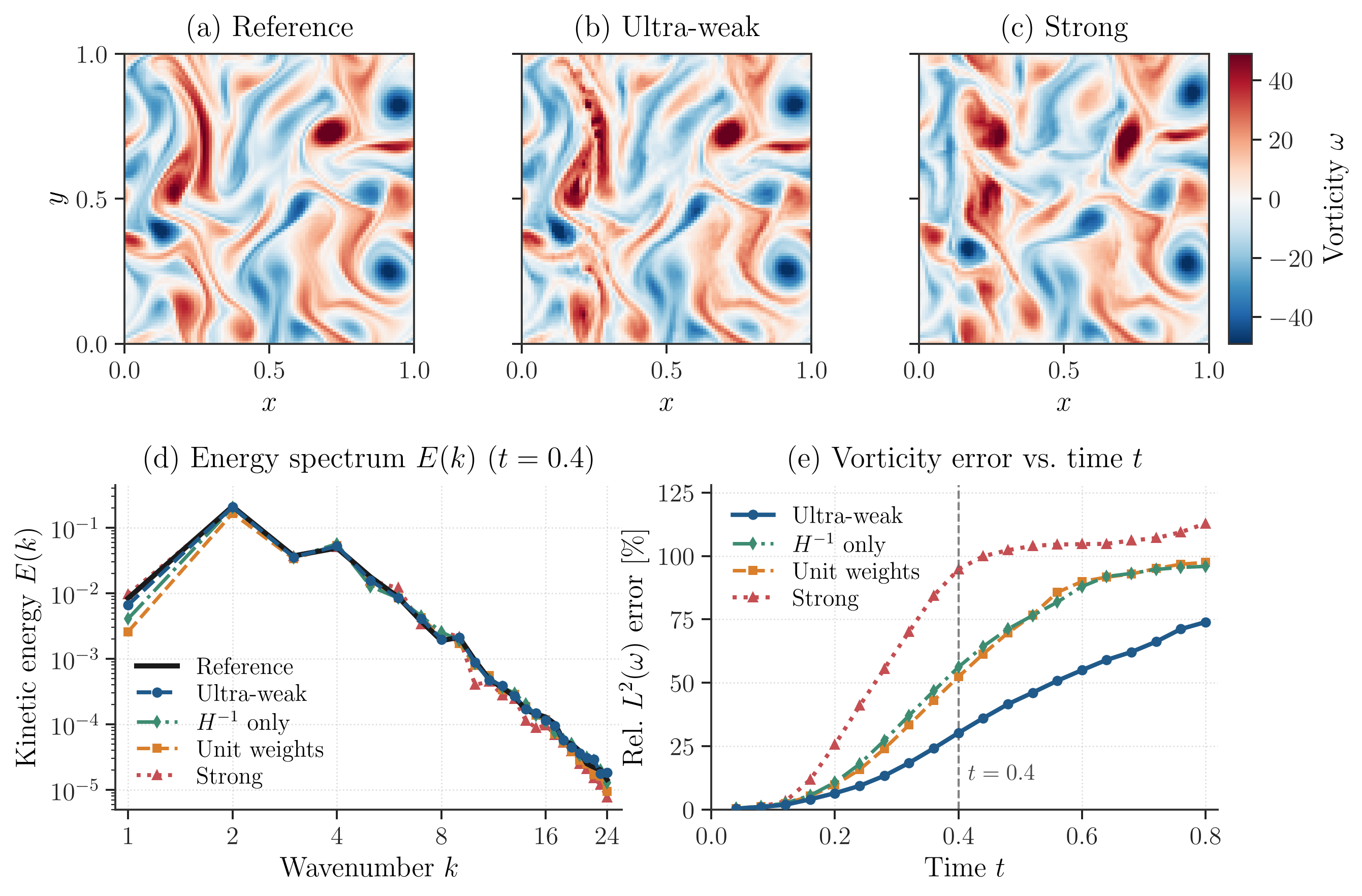}
  \caption{Forced Kolmogorov flow at $\Rey = 10^4$ under SOAP. (a)--(c) Vorticity $\omega(x,y,0.4)$ for the spectral reference, ultra-weak, and strong solutions. (d) Kinetic-energy spectrum $E(k)$ at $t = 0.4$. (e) Relative $L^2(\omega)$ error versus time across the four ablations.}
  \label{fig:kolm}
\end{figure}

Table~\ref{tab:kolm} and Fig.~\ref{fig:kolm} isolate both weights. With both weights, the ultra-weak formulation reaches $15.62 \pm 0.61\%$ pooled vorticity error over $t \le 0.4$ and $2.8 \pm 0.1\%$ kinetic-energy spectrum error at $t = 0.4$. This cuts vorticity error by a factor of $3.4$ over the strong formulation ($53.11 \pm 1.20\%$). Comparing the Poisson-weight-only ablation against unit weights shows that dropping the $H^{-1}$ Poisson weight raises the spectrum error from $7.3 \pm 0.8\%$ to $20.6 \pm 0.4\%$. Testing all $96 \times 96$ grid modes also matters: truncating to $65 \times 65$ modes ($M = 32$) leaves wavenumbers $33$--$48$ unconstrained and raises $t \le 0.4$ error to $19.6\%$. Beyond $t = 0.4$, chaotic sensitivity causes late-time phase drift across all methods (Fig.~\ref{fig:kolm}(e)), bringing the pooled $t \le 0.8$ vorticity error to $45.20 \pm 1.59\%$ for ultra-weak versus $85.90 \pm 0.89\%$ for strong; note also that the strong baseline's $4.5\%$ spectrum error at $t = 0.4$ reflects energy magnitude rather than phase fidelity.

\begin{table}[htbp]
\centering
\caption{Forced Kolmogorov flow at $\nu = 10^{-4}$ ($12{,}000$ SOAP steps, $27{,}316$ parameters, three initializations). Columns report pooled space--time relative $L^2(\omega)$ errors (\%) and relative $L^2$ error (\%) of the isotropic kinetic-energy spectrum $E(k)$ at $t = 0.4$.}
\label{tab:kolm}
\small
\begin{tabular}{@{}lcccc@{}}
\toprule
Formulation & $t \le 0.2$ (\%) & $t \le 0.4$ (\%) & $t \le 0.8$ (\%) & $E(k)$ err.\ (\%), $t = 0.4$ \\
\midrule
Ultra-weak, both weights & $\mathbf{3.41 \pm 0.10}$ & $\mathbf{15.62 \pm 0.61}$ & $\mathbf{45.20 \pm 1.59}$ & $\mathbf{2.8 \pm 0.1}$ \\
Ultra-weak, Poisson weight only & $5.76 \pm 0.16$ & $29.65 \pm 0.83$ & $67.07 \pm 0.86$ & $7.3 \pm 0.8$ \\
Ultra-weak, unit weights & $5.10 \pm 0.21$ & $26.06 \pm 0.40$ & $66.23 \pm 0.39$ & $20.6 \pm 0.4$ \\
Strong & $13.04 \pm 0.84$ & $53.11 \pm 1.20$ & $85.90 \pm 0.89$ & $4.5 \pm 0.3$ \\
\bottomrule
\end{tabular}
\end{table}

\subsection{Viscous Burgers, Kuramoto--Sivashinsky, advection--diffusion, and Korteweg--de Vries}
\label{sec:scalar_evol}

We next test four scalar evolution problems~\cite{wang2024piratenets} where integration by parts removes all spatial derivatives from the network ($p = 0$).

The 1D+1 viscous Burgers equation $\frac{\partial u}{\partial t} + \frac{\partial}{\partial x}(\tfrac12 u^2) - \nu \frac{\partial^2 u}{\partial x^2} = 0$ is solved on $[-1,1] \times [0,1]$ with $\nu = 0.01/\pi$ and $u(x,0) = -\sin(\pi x)$. We march $10$ windows of $2000$ SOAP steps with $128$ Dirichlet sine modes and weights $w_m = (1 + (\tfrac12 h k_m)^2 + (h\nu k_m^2)^2)^{-1/2}$. The ultra-weak formulation reaches $1.55 \pm 0.21\%$ error ($0.98 \pm 0.26\%$ at $t = 1$), compared with $13.91 \pm 1.44\%$ for the strong formulation ($9.0\times$ higher) and $15.34 \pm 2.52\%$ with unit weights. The ablation indicates that dual-norm weighting is essential to the observed improvement over unit-weight ultra-weak training.

\begin{figure}[htbp]
  \centering
  \includegraphics[width=\textwidth]{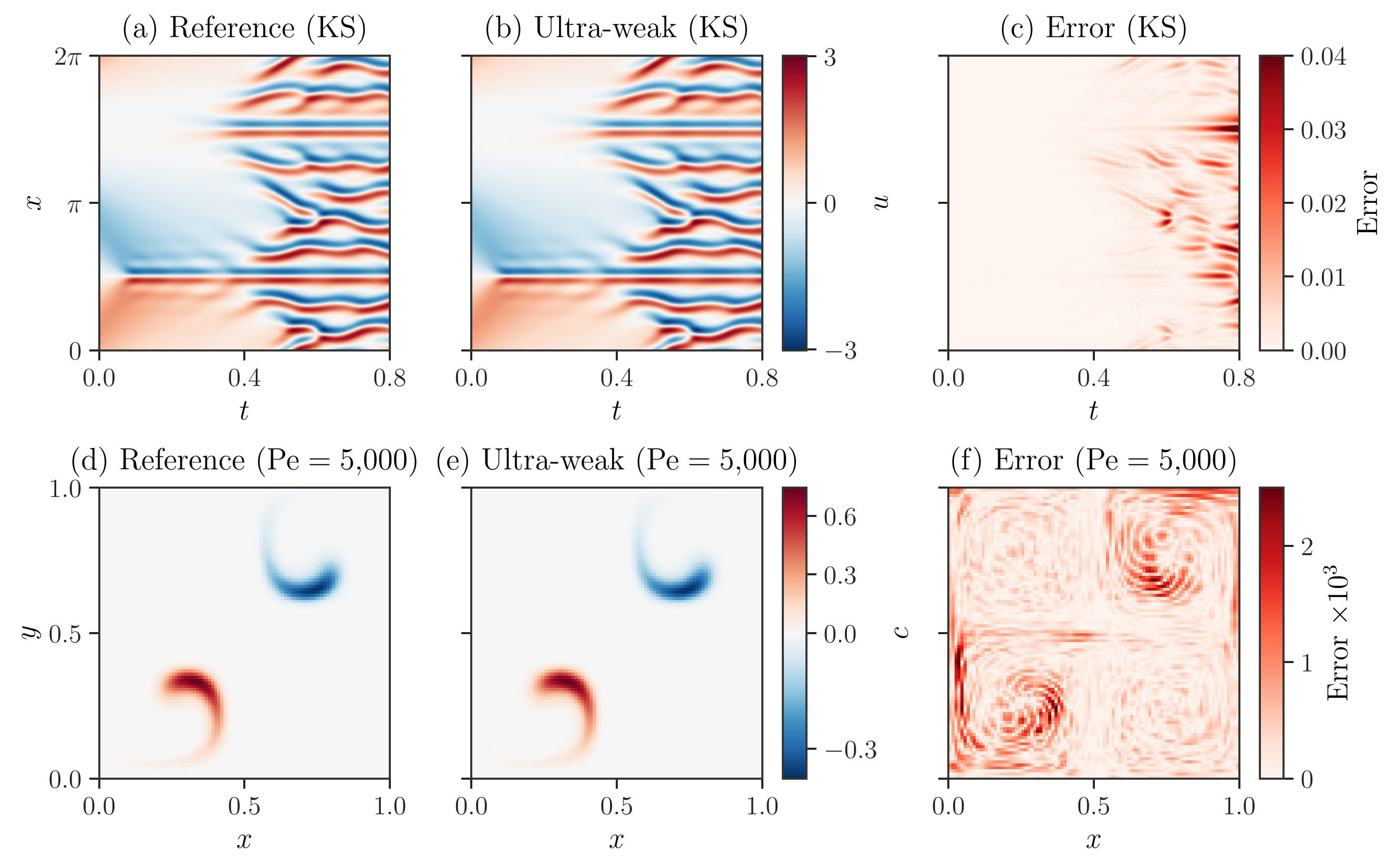}
  \caption{Scalar evolution benchmarks under SOAP. (a)--(c) 1D+1 Kuramoto--Sivashinsky reference, ultra-weak solution, and pointwise error. (d)--(f) 2D+1 advection--diffusion at $\mathrm{Pe} = 5000$ and $t = 1.2$.}
  \label{fig:unsteady}
\end{figure}

On the three periodic scalar equations tested against all grid Fourier modes, SOAP preconditions both formulations well and they yield comparable errors (Fig.~\ref{fig:unsteady}). For chaotic Kuramoto--Sivashinsky, $\frac{\partial u}{\partial t} + c_1 \frac{\partial}{\partial x}(\tfrac12 u^2) + c_2 \frac{\partial^2 u}{\partial x^2} + c_4 \frac{\partial^4 u}{\partial x^4} = 0$ on $[0,2\pi) \times [0,0.8]$ ($40$ windows, $256$ modes), the ultra-weak formulation reaches $1.01 \pm 0.44\%$ ($0.98 \pm 0.41\%$ unweighted) versus $1.03 \pm 0.19\%$ for the strong formulation, without fourth-order automatic differentiation. For 2D+1 cellular advection--diffusion, $\frac{\partial c}{\partial t} + \frac{\partial (u c)}{\partial x} + \frac{\partial (v c)}{\partial y} - D\Delta c = 0$ at $\mathrm{Pe} = 5000$ ($12$ windows, $96 \times 96$ modes, diffusion-only weights), the ultra-weak formulation reaches $0.380 \pm 0.003\%$ ($0.375 \pm 0.007\%$ unweighted) versus $0.385 \pm 0.003\%$ strong. For Korteweg--de Vries, $\frac{\partial u}{\partial t} + \frac{\partial}{\partial x}(\tfrac12 u^2) + \delta^2 \frac{\partial^3 u}{\partial x^3} = 0$ with $\delta = 0.022$ ($10$ windows, $511$ modes), unit-weight ultra-weak reaches $0.037 \pm 0.012\%$ versus $0.035 \pm 0.004\%$ strong; linear weights raise the SOAP error to $0.122 \pm 0.015\%$ but help under Adam.

\subsection{Effect of network architecture and optimizer}
\label{sec:adam}

To separate the effect of the ultra-weak loss from the separable architecture, Table~\ref{tab:arch_decoupling} compares SPINNs against dense Fourier-feature PirateNets~\cite{wang2024piratenets} under both formulations on 2D lid-driven cavity flow and 3D+1 Cahn--Hilliard. Every model on a given problem uses the same approximate parameter count, optimizer, and iteration budget ($20{,}000$ SOAP + $1500$ L-BFGS-B steps on the cavity; $12{,}000$ SOAP steps across $10$ windows on 3D+1 Cahn--Hilliard). Because high-order automatic differentiation on dense networks is expensive per point on CPU, the strong dense baselines and the 3D dense ultra-weak baseline represent a cost-constrained trade-off that evaluates fewer points per step as listed in the table, whereas the 2D dense ultra-weak PirateNet uses the exact same $6400$-point quadrature grid as the SPINN. On both problems, the ultra-weak loss drives the main accuracy gain for both architectures. On the cavity, dense PirateNet drops from $72.4\%$ (velocity--pressure) and $132.9\%$ (streamfunction) to $8.41 \pm 3.14\%$. Under the ultra-weak loss at matched iteration counts, separable SPINNs reach lower error than dense PirateNets on both problems ($1.97 \pm 0.28\%$ versus $8.41 \pm 3.14\%$ on the cavity; $1.38 \pm 0.02\%$ versus $3.49 \pm 0.02\%$ and $1.87 \pm 0.04\%$ in 3D).

\begin{table}[htbp]
\centering
\caption{Comparison of separable SPINNs and dense Fourier-feature PirateNets~\cite{wang2024piratenets} under both formulations with matched parameter counts, optimizers, and iteration budgets (three initializations). Points lists spatial quadrature or collocation points evaluated per step.}
\label{tab:arch_decoupling}
\resizebox{\textwidth}{!}{%
\begin{tabular}{@{}llccccccc@{}}
\toprule
Problem & Architecture & Formulation & Iterations & Params & Points & Order & Rel.\ $L^2$ error (\%) & Ghia $u$ / $t=0.25$ \\
\midrule
Cavity, $\Rey = 1000$ & SPINN & Ultra-weak & $20{,}000 + 1500$ & 15,192 & 6,400 & 1 & $\mathbf{1.97 \pm 0.28}$ & Ghia $u$: $0.53\%$ \\
 & SPINN & Strong, $\psi$ & $20{,}000 + 1500$ & 15,192 & 6,400 & 4 & $57.73 \pm 16.60$ & Ghia $u$: $41.92\%$ \\
 & Dense PirateNet & Ultra-weak & $20{,}000 + 1500$ & 15,160 & 6,400 & 1 & $8.41 \pm 3.14$ & Ghia $u$: $1.36\%$ \\
 & Dense PirateNet & Strong, $(u,v,p)$ & $20{,}000 + 1500$ & 15,234 & 1,024 & 2 & $72.35 \pm 13.14$ & Ghia $u$: $41.1\%$ \\
 & Dense PirateNet & Strong, $\psi$ & $20{,}000 + 1500$ & 15,160 & 576 & 4 & $132.90 \pm 13.75$ & Ghia $u$: $41.4\%$ \\
\midrule
3D+1 Cahn--Hilliard & SPINN & Ultra-weak & $12{,}000$ & 18,028 & $32^3$ & 0 & $\mathbf{1.38 \pm 0.02}$ & $t=0.25$: $1.56\%$ \\
 & SPINN & Strong & $12{,}000$ & 18,028 & $32^3$ & 4 & $48.64 \pm 0.33$ & $t=0.25$: $58.98\%$ \\
 & Dense PirateNet & Ultra-weak & $12{,}000$ & 18,061 & $16^3$ & 0 & $3.49 \pm 0.02$ & $t=0.25$: $5.20\%$ \\
 & Dense PirateNet & Split $(u,\mu)$ & $12{,}000$ & 18,101 & 1,024 & 2 & $1.87 \pm 0.04$ & $t=0.25$: $2.26\%$ \\
\bottomrule
\end{tabular}%
}
\end{table}

Table~\ref{tab:adam} separates the formulation from the optimizer by repeating five problems with Adam at identical iteration counts. Under Adam, the weighted ultra-weak formulation lowers error by factors of $4.0$ on KS, $4.8$ on KdV, and $1.6$ on Kolmogorov flow. The dual-norm weights precondition stiffness that first-order optimizers cannot remove. On the strong Kolmogorov baseline, Adam reaches a lower error than SOAP ($38.17\%$ versus $53.11\%$), suggesting that second-order preconditioning of an ill-conditioned strong vorticity--streamfunction loss can amplify high-frequency noise on early windows. On the cavity, neither the ultra-weak formulation with Adam nor the strong formulation with SOAP reaches the convective cavity solution within the fixed iteration budget; only the ultra-weak formulation with SOAP does.

\begin{table}[htbp]
\centering
\caption{Relative $L^2$ error (\%) of strong and ultra-weak SPINNs with Adam and SOAP at identical iteration counts (three initializations). Korteweg--de Vries uses dual-norm weights with Adam and unit weights with SOAP. Bold marks the lower mean error per optimizer.}
\label{tab:adam}
\resizebox{\textwidth}{!}{%
\begin{tabular}{@{}llcccccc@{}}
\toprule
 & & \multicolumn{2}{c}{Cavity, $\Rey = 1000$} & Kolmogorov & Kuramoto-- & Advection-- & Korteweg-- \\
Formulation (SPINN) & Optimizer & before L-BFGS-B & after L-BFGS-B & $t \le 0.4$ & Sivashinsky & diffusion & de Vries \\
\midrule
Strong SPINN & Adam & $\mathbf{100.68 \pm 4.18}$ & $102.18 \pm 1.61$ & $38.17 \pm 0.73$ & $24.73 \pm 5.02$ & $4.44 \pm 0.22$ & $13.87 \pm 2.33$ \\
Ultra-weak SPINN & Adam & $175.01 \pm 18.85$ & $\mathbf{84.96 \pm 2.27}$ & $\mathbf{24.45 \pm 0.15}$ & $\mathbf{6.13 \pm 1.99}$ & $\mathbf{4.41 \pm 0.14}$ & $\mathbf{2.87 \pm 0.12}$ \\
\midrule
Strong SPINN & SOAP & $59.05 \pm 14.70$ & $57.73 \pm 16.60$ & $53.11 \pm 1.20$ & $1.03 \pm 0.19$ & $0.385 \pm 0.003$ & $\mathbf{0.035 \pm 0.004}$ \\
Ultra-weak SPINN & SOAP & $\mathbf{2.95 \pm 0.29}$ & $\mathbf{1.97 \pm 0.28}$ & $\mathbf{15.62 \pm 0.61}$ & $\mathbf{1.01 \pm 0.44}$ & $\mathbf{0.380 \pm 0.003}$ & $0.037 \pm 0.012$ \\
\bottomrule
\end{tabular}%
}
\end{table}

\section{Conclusions}
\label{sec:conclusions}

We introduced an ultra-weak Petrov--Galerkin formulation for $d$-dimensional separable physics-informed neural networks. Fixed Fourier, sine, and Legendre--Galerkin test functions absorb all spatial derivatives of order two or higher, and modal weights approximate a dual norm. Across eight problems with matched networks, learning-rate schedules, and iteration counts, the ultra-weak formulation lowers error by factors of $3.4$ to $35.4$ on 3D+1 Cahn--Hilliard, steady lid-driven cavity flow, forced Kolmogorov flow, and viscous Burgers. On Rayleigh--B\'enard convection, it tracks the supercritical convective branch where balanced strong baselines collapse to a near-conducting state. On three periodic scalar equations, both formulations yield comparable errors under SOAP while the ultra-weak formulation lowers error by factors of $4.0$ on KS and $4.8$ on KdV under Adam. Comparing separable networks against dense PirateNets under both formulations confirms that the ultra-weak loss drives the main accuracy gain while separable networks reach lower error without dense $N^d$ network evaluations in three dimensions.

Three limits remain. First, one-dimensional test quadratures require tensor-product domains and divergence-form PDEs (with each PDE family requiring its weak form to be derived once); handling general non-rectangular geometries without losing separability will require multi-patch decompositions or immersed-boundary formulations. Second, the test space must resolve both the grid and thin boundary layers, as seen in the $M = 32$ Kolmogorov truncation and the corner eddies at $\Ra = 10^6$. Third, classical finite-element and pseudospectral solvers remain faster for a single forward solve; the purpose of this formulation is to make continuous low-rank neural solvers reliable on stiff fourth-order and coupled problems where the strong formulation fails.

\section{Acknowledgments}

The authors acknowledge the financial support provided by the National Council for Scientific and Technological Development (CNPq), Brazil (Grant No. 420852/2025-5). Additionally, this study was financed in part by the Coordena\c{c}\~ao de Aperfei\c{c}oamento de Pessoal de N\'{\i}vel Superior - Brasil (CAPES) - Finance Code~001.

\section*{Code and data availability}

All source code, per-case benchmark scripts, compressed binary reference solutions, saved results, and figure-generation scripts will be made publicly available upon publication at \url{https://github.com/brunopjacob/ultra-weak-spinn} under the MIT license.

\appendix
\setcounter{table}{0}
\renewcommand{\theHtable}{A.\arabic{table}}

\section{Problem configurations}
\label{app:config}

Table~\ref{tab:config} lists the network sizes, quadrature rules, test spaces, iteration counts, and cosine learning-rate schedules for all eight problems. All SOAP runs use double-precision JAX with preconditioner update frequency $10$; ultra-weak and strong SPINNs share identical schedules on every problem. Parameter counts for evolution problems refer to one time window. For the external baselines in Tables~\ref{tab:ldc} and~\ref{tab:arch_decoupling}, the velocity--pressure cavity SPINN uses $3\times 10^{-3} \to 10^{-4}$, the dense strong velocity--pressure cavity PirateNet uses $3\times 10^{-3} \to 5\times 10^{-5}$, and both 3D dense PirateNet variants use $3\times 10^{-3} \to 10^{-4}$ at identical iteration counts. In the Adam ablation (Table~\ref{tab:adam}), the lid-driven cavity uses $3\times 10^{-3} \to 5\times 10^{-5}$ while all evolution problems keep the exact schedules in Table~\ref{tab:config}.

All trajectory errors in Tables~\ref{tab:summary}--\ref{tab:adam} are pooled space--time relative $L^2$ errors, $\|u_\theta - u_{\mathrm{ref}}\|_{2} / \|u_{\mathrm{ref}}\|_{2}$, evaluated over the spatial grid and saved time snapshots. Figure~\ref{fig:kolm}(e) and Fig.~\ref{fig:ch3d}(f) show instantaneous relative $L^2$ errors at each window endpoint. The 3D+1 Cahn--Hilliard initial condition is $u_0(\bx) = 0.23\cos(x+y-z) + 0.19\sin(2x-y+z) + 0.17\cos(x-2y-z) + 0.16\sin(x+y+2z) + 0.12\cos(2x+2y-z) - 0.11\sin(x-2y+2z)$. The 1D+1 KS problem uses $c_1 = 100/16$, $c_2 = 100/256$, $c_4 = 100/65536$, and $u_0(x) = \cos(x)(1 + \sin x)$ on $[0, 2\pi)$. The 2D+1 advection--diffusion problem uses cellular velocity $(u, v) = (\sin(2\pi x)\cos(2\pi y), -\cos(2\pi x)\sin(2\pi y))$ on $[0,1)^2$, diffusivity $D = 2\times 10^{-4}$, and two periodic Gaussians of width $0.045$ centered at $(0.35, 0.30)$ (amplitude $+1$) and $(0.70, 0.65)$ (amplitude $-0.5$). The 1D+1 KdV problem uses $x \in [-1, 1)$, $t \in [0, 1]$, and $u_0(x) = \cos(\pi x)$.

\begin{table}[H]
\centering
\caption{Configurations of the eight benchmarks. GL denotes Gauss--Legendre nodes; for evolution problems the last quadrature factor is the number of temporal GL nodes per window. Steady 2D problems follow SOAP with $1500$ L-BFGS-B steps.}
\label{tab:config}
\resizebox{\textwidth}{!}{%
\begin{tabular}{@{}lcccccccc@{}}
\toprule
Problem & SOAP steps & Cosine LR & Windows & Quadrature & Test functions & Rank & 1D networks & Params \\
\midrule
3D+1 Cahn--Hilliard & $10 \times 1200$ & $5\times 10^{-3} \to 10^{-4}$ & 10, $h=0.025$ & $32^3 \times 4$ & $32^3$ Fourier & 48 & $3 \times (32\to 48^2\to 48)$; $t$: $1\to 20^2\to 48$ & 18,028 \\
Lid-driven cavity & $20{,}000$ (+1500) & $5\times 10^{-3} \to 5\times 10^{-5}$ & -- & $80\times 80$ GL & $32\times 32$ clamped & 28 & $2\times(17\to 44^3\to 28)$ & 15,192 \\
Rayleigh--B\'enard & $20{,}000$ (+1500) & $2\times 10^{-3} \to 5\times 10^{-5}$ & -- & $96\times 64$ GL & $40\times 32$ per eq. & $28+28$ & $4\times(17\to 36^3\to 28)$ & 22,576 \\
Kolmogorov flow & $20 \times 600$ & $5\times 10^{-3} \to 3\times 10^{-4}$ & 20, $h=0.04$ & $96^2\times 4$ & $96\times 96$ Fourier & $64+24$ & $2\times(40\to 64^2\to 88)$; $t$: $1\to 20^2\to 88$ & 27,316 \\
Viscous Burgers & $10 \times 2000$ & $8\times 10^{-3} \to 10^{-4}$ & 10, $h=0.10$ & $512\times 8$ & 128 sine & 32 & $1\to 40^2\to 32$; $t$: $1\to 24^2\to 32$ & 4,480 \\
Kuramoto--Sivashinsky & $40 \times 1500$ & $10^{-2} \to 5\times 10^{-5}$ & 40, $h=0.02$ & $256\times 6$ & 256 Fourier & 24 & $48\to 32^2\to 24$; $t$: $1\to 16^2\to 24$ & 4,128 \\
Advection--diffusion & $12 \times 600$ & $8\times 10^{-3} \to 3\times 10^{-4}$ & 12, $h=0.10$ & $96^2\times 5$ & $96\times 96$ Fourier & 36 & $2\times(32\to 32^2\to 36)$; $t$: $1\to 12^2\to 36$ & 7,248 \\
Korteweg--de Vries & $10 \times 1000$ & $8\times 10^{-3} \to 10^{-4}$ & 10, $h=0.10$ & $511\times 8$ & 511 Fourier & 32 & $16\to 40^2\to 32$; $t$: $1\to 24^2\to 32$ & 5,080 \\
\bottomrule
\end{tabular}%
}
\end{table}

\bibliographystyle{elsarticle-num}
\bibliography{references}

\end{document}